\documentclass[letterpaper, 10 pt, conference]{ieeeconf}
\pdfoutput=1

\IEEEoverridecommandlockouts
\usepackage{booktabs}
\usepackage{cite}
\usepackage{graphicx}
\usepackage{times}
\usepackage{amsmath}
\usepackage{xspace}
\usepackage[breaklinks=true,bookmarks=false]{hyperref}

\newcommand{\sysname}{\texttt{RaTrack2}\xspace}
\newcommand{\ratrack}{\texttt{RaTrack}\xspace}

\title{\LARGE \bf
RaTrack2: Revisiting Moving Object Detection and Tracking with \\ 4D Radar Point Cloud
}

\author{Aldrich Zhijun Pan and Hantao Zhong
\thanks{Aldrich Zhijun Pan (published previously as Zhijun Pan) is with the Creative Computing Institute, University of the Arts London, United Kingdom. This work was partly done when he was with the Royal College of Art, United Kingdom.}
\thanks{Hantao Zhong is with the University of Cambridge, United Kingdom.}
}

\begin{document}

\maketitle
\thispagestyle{empty}
\pagestyle{empty}

\begin{abstract}
4D imaging radars offer a robust and affordable means of perceiving dynamic environments. Our previous work, \ratrack, advocated class-agnostic tracking of moving objects without 3D bounding boxes, based on motion segmentation and clustering of radar points. In this work, we present \sysname, which builds on this idea and revisits each of its modules. \sysname combines a lightweight backbone network that explicitly exploits the Doppler measurement over several frames, a size-aware clustering of the moving points, and a Kalman filter-based data association. We also refine the point-based evaluation so that all methods are assessed in the same way. On the View-of-Delft dataset, \sysname attains 88.7 HOTA and 96.8 sAMOTA, compared to 69.7 and 80.5 for the best box-based baselines, with a network of 0.52\,M parameters that is trained in about six minutes on a laptop GPU.
\end{abstract}

\section{Introduction}

Accurate perception of dynamic environments is pivotal for mobile autonomy, and 4D mmWave radar is appealing for it due to its resilience against challenging weather and illumination conditions, its cost-effectiveness, and its ability to measure the radial velocity of every point. However, the noise and sparsity of radar point clouds undermine the type classification and bounding box regression that the prevalent tracking-by-detection paradigm~\cite{weng20203d} relies on. Recent works on radar point clouds have accordingly studied the segmentation and tracking of moving instances~\cite{zeller2024rit, zeller2024radartracker, guo2025radarmask, liaw2026moving}, as well as box-based 3D multi-object tracking with 4D radar~\cite{liu2024which}.

In our previous work, \ratrack~\cite{pan2024ratrack}, we therefore argued that for effective multi-object tracking, class-agnostic detection is often adequate, and the conventional reliance on 3D bounding boxes becomes redundant if distinct point clusters can be utilised. Moving object detection was restructured into motion segmentation and clustering, and the clusters were associated across frames. This idea remains valid, and several observations made since then indicate that it can be taken further. The Doppler measurement can be exploited more explicitly than as an input feature, also across more than two frames. A single neighbourhood radius is not suited to road users whose extent differs by an order of magnitude. Objects are frequently missed for a few frames, so that tracks should be kept beyond the previous frame. Finally, when cluster-based and box-based methods are compared, unmatched predictions should be counted for both.

Driven by these observations, we present \sysname, which retains the idea of~\cite{pan2024ratrack} and revisits its modules. Our backbone network encodes every radar point cloud once and fuses it with the previous frames after ego-motion compensation, where temporal neighbours are searched after warping the past points by their radial displacement, and the velocity is predicted as a residual to the measured radial component. Besides motion segmentation, the network predicts for every point an offset to the centre of its object and the size of its object, and the moving points are clustered with a neighbourhood radius that depends on the predicted size. The objects are then tracked by a Kalman filter that uses the Doppler measurement in its update and keeps unmatched tracks for a number of frames.

Evaluated on the View-of-Delft (VoD) dataset~\cite{palffy2022multi}, \sysname attains 88.7 HOTA and 96.8 sAMOTA, compared to 69.7 HOTA and 80.5 sAMOTA for the best box-based baselines. The network has 0.52\,M parameters, requires no custom compiled operators, and is trained in about six minutes on a laptop GPU.

\section{Proposed Method}\label{method}

\begin{figure*}[!tbp]
  \centering
  \includegraphics[width=\textwidth]{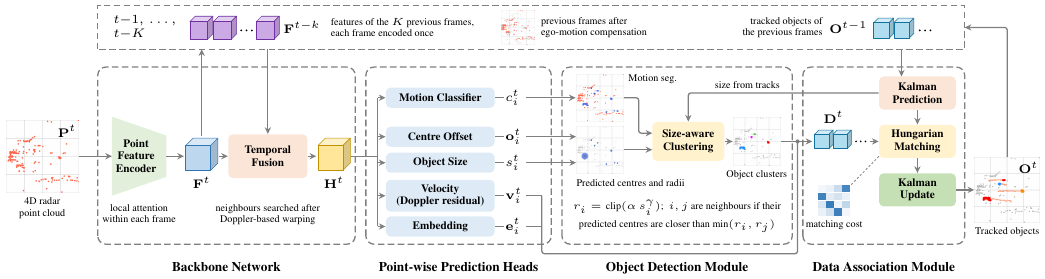}
  \vspace{-1.5em}
  \caption{Overall network pipeline of \sysname. Note that radar 3D points are shown in the bird's eye view for visualisation. The examples are outputs of our model on a validation frame.}
  \label{fig:pipeline}
  \vspace{-1em}
\end{figure*}

\noindent\textbf{Problem formulation.} As in~\cite{pan2024ratrack}, we consider online moving object detection and tracking with 4D automotive radar. The input is a sequence of radar point clouds $\{\mathbf{P}^t\}_{t=1}^{T}$, where each point $\mathbf{p}_i^t$ is characterised by its 3D position $\mathbf{x}_i^t$, its radar cross-section, and its measured and ego-motion compensated radial velocities $v_{r,i}^t$ and $v_{c,i}^t$. We denote by $\mathbf{u}_i^t$ the line of sight of a point, and assume the ego-motion to be given as the relative pose $\mathbf{T}^{t\leftarrow t-k}$ from frame $t-k$ to frame $t$. For each frame, the objective is to detect the moving objects as subsets of its points in a class-agnostic manner, without regressing 3D bounding boxes, and to associate them with the objects tracked so far. The overall pipeline is shown in Fig.~\ref{fig:pipeline}.

\subsection{Backbone Network}\label{backbone}

\noindent\textbf{Point feature encoder.} On receiving a new point cloud $\mathbf{P}^t$, our point feature encoder (PFE) extracts latent features for each point from its position, radar cross-section and compensated radial velocity. It consists of two local attention layers~\cite{zhao2021pointtransformer}, in which every point $i$ attends to its 12 nearest neighbours $j$ in the ground plane. The relative position and the differences in radial velocity and radar cross-section are encoded by an MLP into $\mathbf{r}_{ij}$, which enters both the attention weights and the aggregated values:
\begin{equation}\label{eq:att}
     \mathbf{f}_i \leftarrow \mathbf{f}_i + \mathbf{W}\sum_{j}\mathrm{softmax}_j\Big(\tfrac{\mathbf{q}_i^\top\mathbf{k}_j}{\sqrt{d}} + \mathbf{w}^\top\mathbf{r}_{ij}\Big)(\mathbf{v}_j + \mathbf{V}\mathbf{r}_{ij})
\end{equation}
where $\mathbf{q}_i$, $\mathbf{k}_j$ and $\mathbf{v}_j$ are linear projections of the point features, and each layer is followed by an MLP. Each point cloud is encoded only once, and its features are stored for the next $K$ frames.

\noindent\textbf{Temporal fusion.} A single radar point cloud is too sparse to reliably distinguish moving objects from clutter. We therefore let every point of the current frame attend to its neighbours in the current frame and in the $K$ previous frames, whose points are transformed into the current sensor frame using the ego-motion. To find the temporal neighbours, we leverage the Doppler measurement. A point observed $k$ frames ago has since been displaced along its line of sight by $v_{c,j}^{t-k}\,k\Delta$, where $\Delta$ is the frame interval, and the past points are warped accordingly before the neighbour search:
\begin{equation}\label{eq:shift}
     \tilde{\mathbf{x}}_j^{t-k} = \mathbf{T}^{t\leftarrow t-k}\,\mathbf{x}_j^{t-k} + v_{c,j}^{t-k}\,k\Delta\;\mathbf{R}^{t\leftarrow t-k}\,\mathbf{u}_j^{t-k}
\end{equation}
where $\mathbf{R}^{t\leftarrow t-k}$ is the rotation of $\mathbf{T}^{t\leftarrow t-k}$. After warping, the points of a moving object are aligned with their own history up to the tangential motion, which does not hold for clutter. The relative encoding of a temporal neighbour further contains its time offset and the velocity that it implies. Three such attention layers are applied, in which the features of past points receive a temporal embedding, and a max-pooled global feature of the frame is then attached to the feature of each point.

\noindent\textbf{Prediction heads.} Five linear heads decode the fused features of each point into a) a moving possibility score $c_i^t\in[0,1]$; b) an offset from the point to the centroid of the radar points of its object, giving the predicted centre $\hat{\mathbf{c}}_i^t$; c) the size $s_i^t$ of its object, defined as half the diagonal of its bounding box in the ground plane and predicted on a logarithmic scale; d) the velocity $\mathbf{v}_i^t$ of its object; and e) a unit-norm embedding $\mathbf{e}_i^t$ used for data association. As the radar directly measures the radial component of the velocity, the velocity head only predicts a residual $\delta_i^t$ to this component and the unobserved tangential component $\tau_i^t$:
\begin{equation}\label{eq:vel}
     \mathbf{v}_i^t = (v_{c,i}^t + \delta_i^t)\,\mathbf{u}_i^t + \tau_i^t\,\mathbf{u}_i^{t\perp}
\end{equation}
where $\mathbf{u}_i^{t\perp}$ is perpendicular to the line of sight in the ground plane.

\subsection{Object Detection Module}\label{detection}

As in~\cite{pan2024ratrack}, objects are detected in a bottom-up fashion, where points are first classified into moving and static by a threshold $\zeta_{mov}$ on $c_i^t$, and the moving points are then aggregated into object clusters. With a single neighbourhood radius, a value that is large enough for a car merges pedestrians walking side by side, whereas a value that separates the pedestrians splits the car. We therefore cluster the predicted centres instead of the points, and set the neighbourhood radius of each point according to the predicted object size:
\begin{equation}\label{eq:radius}
     r_i^t = \mathrm{clip}\big(\alpha\,(s_i^t)^{\gamma},\; r_{min},\; r_{max}\big)
\end{equation}
Two moving points $i$ and $j$ are neighbours if $\|\hat{\mathbf{c}}_i^t-\hat{\mathbf{c}}_j^t\| \leq \min(r_i^t, r_j^t)$ in the ground plane, and each connected component of neighbouring points forms an object. The clustering remains class-agnostic, as the size is a continuous quantity and no object category is estimated. To avoid splitting a vehicle whose size is underestimated in a frame, each tracked object keeps the largest size that has been estimated for it, and moving points near a confirmed, vehicle-sized track are assigned this size if their own is smaller.

\begin{table*}[!tbp]\footnotesize
    \centering
    \caption{Performance of RaTrack2 and baselines on VoD. Baselines with (I) use an ideal association in place of their tracker and serve as a reference.}
    \renewcommand\arraystretch{1}
    \setlength\tabcolsep{12pt}%
    \resizebox{\textwidth}{!}{%
    \begin{tabular}{@{}lccccccc@{}}
    \toprule
    Method  & HOTA [\%] $\uparrow$ & DetA [\%] $\uparrow$ & AssA [\%] $\uparrow$ & MOTA [\%] $\uparrow$ & sAMOTA [\%] $\uparrow$ & AMOTA [\%] $\uparrow$ & AMOTP [\%] $\uparrow$ \\
    \midrule
    CenterPoint~\cite{yin2021center} (I) & 80.3 & 76.4 & 84.6 & 93.1 & -- & -- & -- \\
    CenterPoint-PP~\cite{yin2021center, lang2019pointpillars} (I) & 76.0 & 71.9 & 80.5 & 90.7 & -- & -- & -- \\
    AB3DMOT~\cite{weng20203d} (I) & 69.0 & 63.1 & 75.6 & 76.8 & -- & -- & -- \\
    AB3DMOT-PP~\cite{weng20203d, lang2019pointpillars} (I) & 75.8 & 72.1 & 80.0 & 92.0 & -- & -- & -- \\
    \midrule
    CenterPoint~\cite{yin2021center} & 64.0 & 68.2 & 60.2 & 72.7 & 80.45 & 34.16 & 76.39 \\
    CenterPoint-PP~\cite{yin2021center, lang2019pointpillars} & 69.1 & 65.4 & 73.2 & 72.9 & 77.30 & 31.96 & 71.48 \\
    AB3DMOT~\cite{weng20203d} & 69.7 & 64.7 & 75.4 & 72.3 & 78.99 & 32.78 & 73.67 \\
    AB3DMOT-PP~\cite{weng20203d, lang2019pointpillars} & 63.9 & 62.5 & 65.5 & 69.8 & 77.00 & 31.93 & 69.51 \\
    Non-learning baseline & 64.5 & 60.8 & 68.5 & 62.2 & 82.38 & 36.82 & 81.70 \\
    \ratrack~\cite{pan2024ratrack} & 81.4 & 77.3 & 85.9 & 80.8 & 90.77 & 44.23 & 89.85 \\
    \midrule
    \textbf{\sysname} & \textbf{88.7} & \textbf{87.8} & \textbf{89.5} & \textbf{89.0} & \textbf{96.82} & \textbf{50.16} & \textbf{97.24} \\
    \bottomrule
    \end{tabular}
    }
    \label{main_table}
    \vspace{-1em}
\end{table*}

\subsection{Data Association Module}\label{association}

For each tracked object, we maintain its position $\mathbf{p}_m$ and velocity $\mathbf{v}_m$ in a fixed frame obtained from the ego-motion, and propagate them with a Kalman filter~\cite{kalman1960new} under a constant velocity model. A detected object $k$ is represented by the means of its predicted centres $\hat{\mathbf{c}}_k^t$, velocities and embeddings $\mathbf{e}_k^t$, and by the median of its radial velocities $v_{c,k}^t$ with the line of sight $\mathbf{u}_k^t$. Detected objects are matched with the predicted tracks using the Hungarian algorithm~\cite{kuhn1955hungarian} on the matching cost
\begin{equation}\label{eq:cost}
     \begin{split}
     a_{k,m}^t = {} & \|\hat{\mathbf{c}}_k^t - \mathbf{p}_m\| + w_r\,|v_{c,k}^t - \mathbf{u}_k^{t\top}\mathbf{v}_m| \\
     & - w_a\cos(\mathbf{e}_k^t, \mathbf{e}_m)
     \end{split}
\end{equation}
where $\mathbf{e}_m$ is the running average of the embeddings matched to the track, and pairs beyond a gate on the distance (2.5\,m, enlarged with the speed of the track and the number of frames since its last match) or on the Doppler difference (2.5\,m/s) are excluded. The state of a matched track is updated with the centre, the predicted velocity and the Doppler velocity, the latter being the projection of the object velocity onto the line of sight. Unmatched tracks are kept for $A$ frames before they are removed, so that an object retains its ID over the frequent frames in which it has too few radar points to be detected.

\subsection{Training}\label{training}

The backbone network is trained with a multi-task loss over its heads:
\begin{equation}\label{loss:overall}
     \begin{split}
     \mathcal{L} = {} & \mathcal{L}_{seg} + \lambda_1\mathcal{L}_{dice} + \lambda_2\mathcal{L}_{off} \\
     & + \lambda_3\mathcal{L}_{vel} + \lambda_4\mathcal{L}_{size} + \lambda_5\mathcal{L}_{emb}
     \end{split}
\end{equation}
where $\mathcal{L}_{seg}$ and $\mathcal{L}_{dice}$ are the binary cross-entropy and the Dice loss~\cite{milletari2016vnet} for motion segmentation, the offsets and velocities are supervised with the smooth $L_1$ loss on the points of moving objects and the sizes on those of all annotated objects, and $\mathcal{L}_{emb}$ is a supervised contrastive loss~\cite{khosla2020supervised} on the mean embedding of each object in each frame. The labels are derived from the object annotations and the odometry, where the velocity of an object is obtained by a local linear fit of its trajectory, and the radar points within the margin around the bounding box of a moving object (c.f. Sec.~\ref{settings}) are labelled as moving if their radial velocity is consistent with the motion of the object. Clustering and data association are not learned.

\section{Experiments}\label{exp}

\subsection{Evaluation Settings}\label{settings}

\noindent\textbf{Dataset.} As in~\cite{pan2024ratrack}, we use the VoD dataset~\cite{palffy2022multi}. The annotations of its test split are not publicly available, thereby we evaluate with its validation split (4 sequences, 1{,}296 frames), which is used neither for training nor for selecting hyperparameters. The training split comprises 13 sequences (5{,}139 frames).

\noindent\textbf{Evaluation.} We follow the point-based evaluation of~\cite{pan2024ratrack}. An object is a set of radar points of the current frame, a predicted and a ground truth object are matched if their point-based IoU is at least 0.25, and the valid objects are the moving objects with at least five radar points. To assess cluster-based and box-based methods in the same way, we refine it in three respects. First, unmatched predictions are counted as false positives for every method. Second, the ground truth is regenerated from the official tracking annotations and the odometry, where an object is labelled as moving if its speed is 0.5\,m/s or more, subject to a consistency check against annotation jitter, as static below 0.2\,m/s, and as ambiguous otherwise. Third, the points outside the area annotated in VoD are ignored, and so are the points within a margin around the bounding boxes of moving or ambiguous objects (0.4\,m horizontally, 2\,m vertically), as the radar returns of an object often fall slightly outside its LiDAR-annotated bounding box. Predictions that mostly consist of points of ambiguous objects, or of moving objects with fewer than five radar points, are ignored as well. The vertical margin was motivated by false positives observed on the validation split and set from statistics of the training sequences. All methods are evaluated on identical ground truth. Note that, with these refinements, the numbers reported here are not directly comparable with those in~\cite{pan2024ratrack}.

\noindent\textbf{Metrics.} We report HOTA with its detection and association accuracies DetA and AssA~\cite{luiten2021hota}, and MOTA~\cite{bernardin2008evaluating}, at a single operating point for each method. For consistency with~\cite{pan2024ratrack}, we also report sAMOTA, AMOTA and AMOTP, computed by the evaluation code of AB3DMOT~\cite{weng20203d}, where we avoid a rounding issue in its recall thresholds.

\noindent\textbf{Baselines.} For AB3DMOT and AB3DMOT-PP, the PointRCNN~\cite{shi2019pointrcnn} and PointPillars~\cite{lang2019pointpillars} detections of~\cite{pan2024ratrack} are tracked by the AB3DMOT tracker~\cite{weng20203d}, and each tracked bounding box is converted into the set of radar points it contains, where sets of fewer than five points are discarded. For CenterPoint~\cite{yin2021center} and CenterPoint-PP, which uses the backbone of PointPillars, we retrain the detectors on the moving objects of the training split and process their detections in the same way. The tracker settings of each baseline are tuned on the validation split itself, separately for the two groups of metrics, which is in favour of these baselines. To separate the detector from the tracker, we also evaluate the four with an ideal association (I), where the identities are taken from the ground truth, the false detections are removed and all other detections are kept, which is their best case. We further include a non-learning baseline, which thresholds the compensated radial velocity at 0.3\,m/s, clusters the remaining points with a single radius of 1.5\,m and tracks the clusters with a Kalman filter. For \ratrack, we use its current public implementation and weight\footnote{\url{https://github.com/azpan/RaTrack}}.

\begin{figure*}[!tbp]
  \centering
  \includegraphics[width=\textwidth]{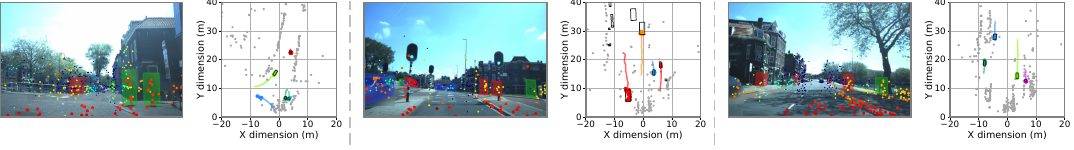}
  \vspace{-1.5em}
  \caption{Qualitative results of \sysname on the validation split. We show on RGB images the ground truth 3D bounding boxes of moving objects and projected radar point clouds. On corresponding bird's eye view figures, we show the detected moving objects and their trajectories, where different colours distinguish multiple object clusters, and the outlines are the ground truth bounding boxes.}
  \label{qual}
  \vspace{-1em}
\end{figure*}

\noindent\textbf{Implementation details.} The point features have 128 channels, the attention layers have four heads, and the embedding has 24 dimensions. In the temporal fusion, a point attends to 12 neighbours in its own frame and to 12 among the $K=4$ previous frames, i.e., 0.4\,s. The network has 0.52\,M parameters. It is trained for 24 epochs with the AdamW optimiser~\cite{loshchilov2019decoupled}, a weight decay of 0.05 and a learning rate that is warmed up to 0.0015 and then follows a cosine schedule, on batches of six samples of four consecutive frames. For data augmentation, we apply a random rotation and a left-right flip, add noise to the points, and randomly drop points and frames of the temporal context. The loss weights $\lambda_1,\dots,\lambda_5$ are 0.5, 1.0, 0.5, 0.5 and 0.2, and we evaluate with an exponential moving average of the network weights. The hyperparameters of the clustering and the tracker are selected by three-fold cross-validation over the training sequences, giving $\zeta_{mov}=0.8$, $\alpha=0.5$, $\gamma=2$, $r_{min}=0.4$\,m, $r_{max}=3$\,m, $A=10$ frames and $w_a=2$, with $w_r=0.5$. Clusters of fewer than three points are discarded, and those of fewer than five points are tracked but not reported. We train three models on all training sequences and report their mean.

\subsection{Overall Performance}

The results are compared in Table~\ref{main_table}. \sysname attains 88.7 HOTA and 96.82 sAMOTA, which corresponds to gains of 19.0 HOTA and 16.4 sAMOTA over the best box-based baselines. These gains are several times larger than the variation across runs (at most 1.5 HOTA). Note that AMOTA averages MOTA over all recall values, for which a perfect tracker obtains about 51. We also show some qualitative results of \sysname in Fig.~\ref{qual}.

Two results support the idea of~\cite{pan2024ratrack}. The non-learning baseline already attains a HOTA close to that of the box-based baselines and a higher sAMOTA, and \ratrack in its current public version reaches 81.4 HOTA with two consecutive frames and without ego-motion. The remaining difference to \sysname lies mostly in the detection (DetA of 77.3 compared to 87.8), and is analysed below.

The box-based baselines attain 63.9 to 69.7 HOTA, with a DetA of at most 68.2. Even with an ideal association (I), they reach 69.0 to 80.3 HOTA and remain below \sysname. Their detections cover 77\% to 93\% of the valid objects, hence a MOTA of up to 93.1 once the false detections are removed. However, they come with many false detections (18\% to 67\% of those evaluated), and the points inside a detected bounding box match an object less accurately than our clusters do (localisation accuracy LocA~\cite{luiten2021hota} of 88.9 to 94.5 for the box-based rows compared to 98.5 for \sysname). With their tracker, the baselines lose up to 16.3 HOTA to these best cases, except AB3DMOT, which slightly exceeds its own as the tracker also reports bounding boxes in frames without a detection.

\begin{table}[!tbp]\footnotesize
    \centering
    \caption{Ablation study results for RaTrack2.}
    \renewcommand\arraystretch{1}
    \setlength\tabcolsep{10pt}%
    \begin{tabular}{@{}lcc@{}}
    \toprule
    Method & HOTA [\%] $\uparrow$ & MOTA [\%] $\uparrow$ \\
    \midrule
    Single radius & 75.0 & 81.9 \\
    Remove track keeping & 68.1 & 79.4 \\
    \textbf{\sysname} & \textbf{83.5} & \textbf{85.7} \\
    \midrule
    Remove the velocity & 76.5 & 77.6 \\
    Remove temporal fusion & 78.6 & 82.4 \\
    Two previous frames & 82.5 & 85.0 \\
    \textbf{\sysname} & \textbf{83.7} & \textbf{85.5} \\
    \bottomrule
    \end{tabular}
    \label{tab:ablation}
    \vspace{-1em}
\end{table}

\begin{figure}[!tbp]
  \centering
  \includegraphics[scale=0.285]{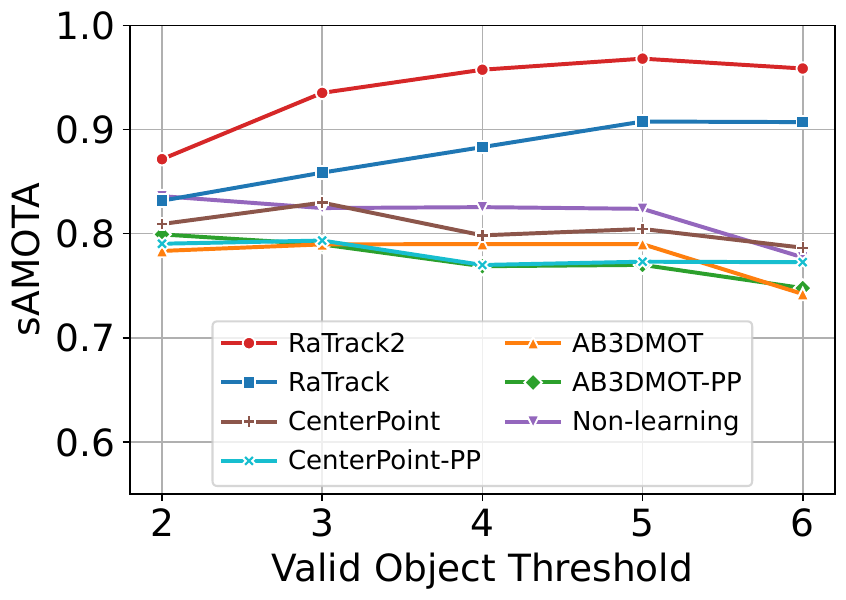}
  \includegraphics[scale=0.285]{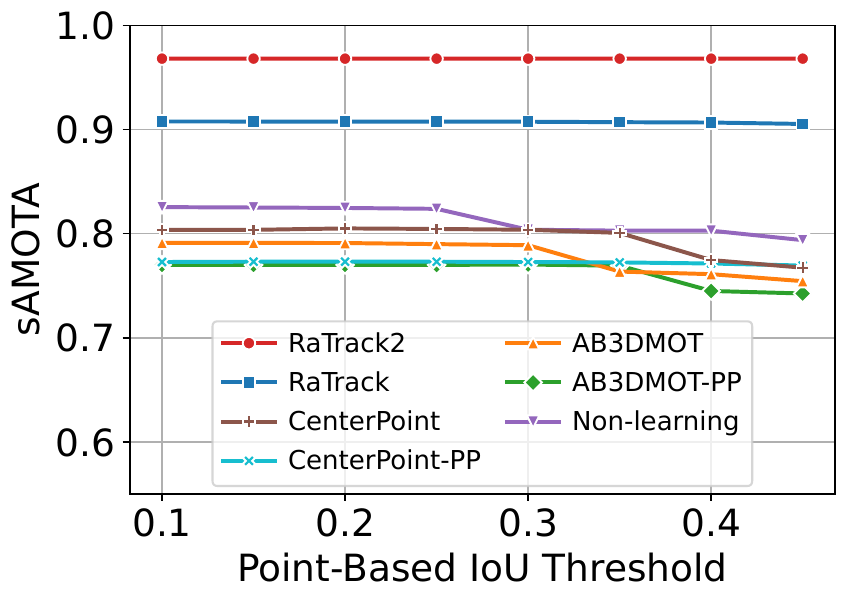}
  \caption{Result comparison between \sysname and baselines on varying valid object thresholds and point-based IoU thresholds.}
  \label{threshold}
  \vspace{-1em}
\end{figure}

\begin{figure}[!tbp]
  \centering
  \includegraphics[scale=0.375]{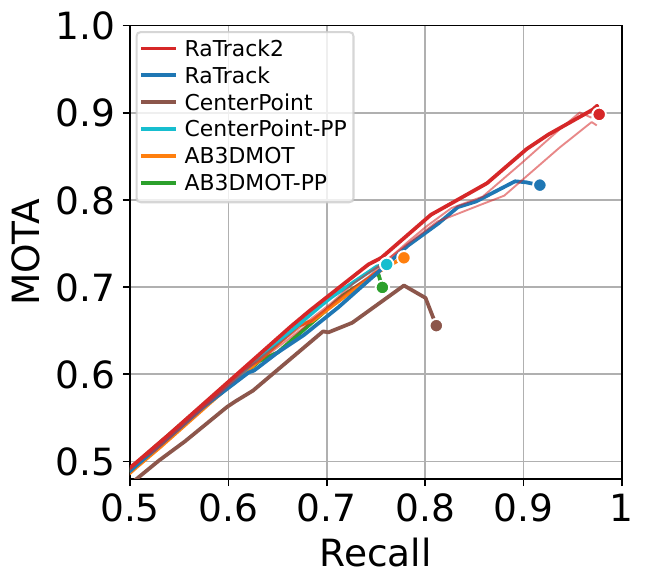}
  \includegraphics[scale=0.375]{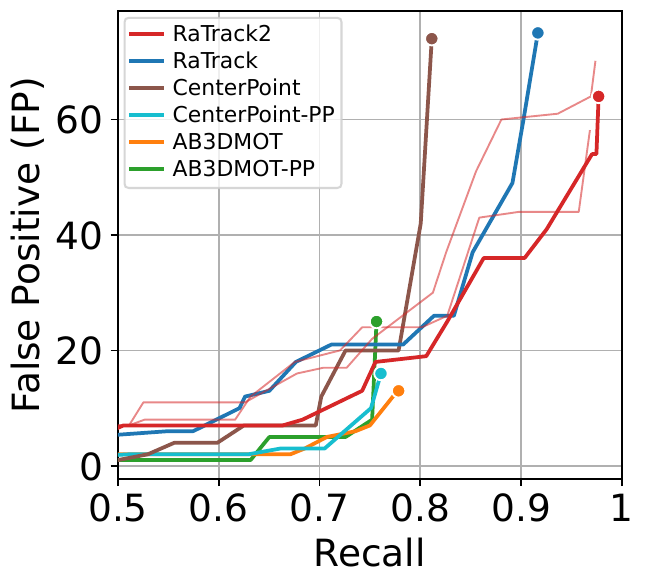}
  \caption{The effect of confidence values on the MOTA and the number of FP, shown for recall values above 0.5. Dots mark the highest recall reached, and thin lines the other runs of \sysname.}
  \label{recall}
  \vspace{-1em}
\end{figure}

\subsection{Ablation Study}\label{ablation}

As the validation split is small (57 trajectories), we compare variants of our method under cross-validation on the training sequences, as shown in Table~\ref{tab:ablation}. The upper part compares the clustering and the data association on the same network outputs, whereas each row of the lower part is the mean of three trainings with their own hyperparameter search, hence the slightly different result of \sysname in the two parts. Here, the runs of \sysname differ by up to 3.7 HOTA, so that smaller differences are not significant.

Regarding clustering and data association, keeping unmatched tracks has the largest impact. Without it, HOTA drops by 15.4, as an object that is missed in a single frame receives a new ID. Replacing the size-aware clustering by a single neighbourhood radius (1\,m, with a velocity threshold of 1.5\,m/s between neighbouring points) reduces HOTA by 8.5. Regarding the network, removing the radial velocity from the input or the temporal fusion decreases HOTA by 7.2 and 5.1 respectively, which confirms that the velocity features remain indispensable, as in~\cite{pan2024ratrack}, and so is the temporal context. Using two previous frames instead of four is within the variation across runs.

\subsection{Sensitivity Analysis}\label{sensitivity}

\noindent\textbf{Thresholds.} As in~\cite{pan2024ratrack}, we vary the minimum number of radar points of a valid object and the point-based IoU threshold, as shown in Fig.~\ref{threshold}, where the minimum number of points of a reported object is set to the valid object threshold for every method. \sysname remains ahead for all thresholds. Its sAMOTA is 96.8 at every IoU threshold from 0.10 to 0.45, which indicates that its clusters match the objects closely, whereas the box-based and the non-learning baselines decrease by up to 3.8 points towards the higher thresholds. For smaller valid object thresholds, \sysname and \ratrack decrease to 87.2 and 83.2 at two points, as objects with so few points are hard to tell from clutter, and \sysname does not form clusters of fewer than three points.

\noindent\textbf{Confidence.} Fig.~\ref{recall} shows the MOTA and the number of false positives along the confidence sweep. \sysname reaches a recall of 97\% with 64 false positives on average, whereas the recall of the box-based baselines ends at 76\% to 81\%, with 13 to 74 false positives.

\noindent\textbf{Efficiency.} On a laptop GPU (RTX 3080 Laptop, 8\,GB), training one model takes about six minutes with 1.8\,GB of GPU memory, and the cross-validation for the hyperparameters about an hour. At inference, the network processes about 600 frames per second in batches, and clustering and tracking take about 1.5\,ms per frame on the CPU.

\section{Conclusion}

In this work, we presented \sysname, which builds on the idea of our previous work, i.e., the utility of motion segmentation and clustering over the conventional dependence on specific object types and bounding boxes, and revisits its modules. On the VoD dataset, it outperforms box-based baselines by a large margin with a lightweight network that is trained in minutes. Several limitations remain. \sysname relies on the vehicle odometry for the ego-motion, objects moving closely together can still be merged into one cluster, and our evaluation is limited to one dataset with a small validation split. We leave these for future work.

\bibliographystyle{IEEEtran}
\bibliography{reference}

\begin{thebibliography}{10}
\providecommand{\url}[1]{#1}
\csname url@rmstyle\endcsname
\providecommand{\newblock}{\relax}
\providecommand{\bibinfo}[2]{#2}
\providecommand\BIBentrySTDinterwordspacing{\spaceskip=0pt\relax}
\providecommand\BIBentryALTinterwordstretchfactor{4}
\providecommand\BIBentryALTinterwordspacing{\spaceskip=\fontdimen2\font plus
\BIBentryALTinterwordstretchfactor\fontdimen3\font minus \fontdimen4\font\relax}
\providecommand\BIBforeignlanguage[2]{{%
\expandafter\ifx\csname l@#1\endcsname\relax
\typeout{** WARNING: IEEEtran.bst: No hyphenation pattern has been}%
\typeout{** loaded for the language `#1'. Using the pattern for}%
\typeout{** the default language instead.}%
\else
\language=\csname l@#1\endcsname
\fi
#2}}

\bibitem{weng20203d}
X.~Weng, J.~Wang, D.~Held, and K.~Kitani, ``{3D} multi-object tracking: A baseline and new evaluation metrics,'' in \emph{Proceedings of the IEEE/RSJ International Conference on Intelligent Robots and Systems}, 2020, pp. 10\,359--10\,366.

\bibitem{zeller2024rit}
M.~Zeller, V.~S. Sandhu, B.~Mersch, J.~Behley, M.~Heidingsfeld, and C.~Stachniss, ``{Radar Instance Transformer}: Reliable moving instance segmentation in sparse radar point clouds,'' \emph{IEEE Transactions on Robotics}, vol.~40, pp. 2357--2372, 2024.

\bibitem{zeller2024radartracker}
M.~Zeller, D.~C. Herraez, J.~Behley, M.~Heidingsfeld, and C.~Stachniss, ``{Radar Tracker}: Moving instance tracking in sparse and noisy radar point clouds,'' in \emph{Proceedings of the IEEE International Conference on Robotics and Automation}, 2024, pp. 16\,170--16\,177.

\bibitem{guo2025radarmask}
Y.~Guo, G.~Peng, and Q.~Gao, ``{RadarMask}: A novel end-to-end sparse millimeter-wave radar sequence panoptic segmentation and tracking method,'' in \emph{Proceedings of the IEEE International Conference on Robotics and Automation}, 2025, pp. 4892--4898.

\bibitem{liaw2026moving}
J.-W. Liaw, C.-C. Wang, and W.-C. Lin, ``Moving instance segmentation on {4D} radar point cloud via {FlowNet3D} with global attention,'' in \emph{Proceedings of the IEEE/RSJ International Conference on Intelligent Robots and Systems}, 2026, pp. 4165--4172.

\bibitem{liu2024which}
J.~Liu, G.~Ding, Y.~Xia, J.~Sun, T.~Huang, L.~Xie, and B.~Zhu, ``Which framework is suitable for online {3D} multi-object tracking for autonomous driving with automotive {4D} imaging radar?'' in \emph{Proceedings of the IEEE Intelligent Vehicles Symposium}, 2024, pp. 1258--1265.

\bibitem{pan2024ratrack}
Z.~Pan, F.~Ding, H.~Zhong, and C.~X. Lu, ``{RaTrack}: Moving object detection and tracking with {4D} radar point cloud,'' in \emph{Proceedings of the IEEE International Conference on Robotics and Automation}, 2024, pp. 4480--4487.

\bibitem{palffy2022multi}
A.~Palffy, E.~Pool, S.~Baratam, J.~F.~P. Kooij, and D.~M. Gavrila, ``Multi-class road user detection with {3+1D} radar in the {View-of-Delft} dataset,'' \emph{IEEE Robotics and Automation Letters}, vol.~7, no.~2, pp. 4961--4968, 2022.

\bibitem{zhao2021pointtransformer}
H.~Zhao, L.~Jiang, J.~Jia, P.~Torr, and V.~Koltun, ``{Point Transformer},'' in \emph{Proceedings of the IEEE/CVF International Conference on Computer Vision}, 2021, pp. 16\,239--16\,248.

\bibitem{yin2021center}
T.~Yin, X.~Zhou, and P.~Kr{\"a}henb{\"u}hl, ``Center-based {3D} object detection and tracking,'' in \emph{Proceedings of the IEEE/CVF Conference on Computer Vision and Pattern Recognition}, 2021, pp. 11\,779--11\,788.

\bibitem{lang2019pointpillars}
A.~H. Lang, S.~Vora, H.~Caesar, L.~Zhou, J.~Yang, and O.~Beijbom, ``{PointPillars}: Fast encoders for object detection from point clouds,'' in \emph{Proceedings of the IEEE/CVF Conference on Computer Vision and Pattern Recognition}, 2019, pp. 12\,689--12\,697.

\bibitem{kalman1960new}
R.~E. Kalman, ``A new approach to linear filtering and prediction problems,'' \emph{Journal of Basic Engineering}, vol.~82, no.~1, pp. 35--45, 1960.

\bibitem{kuhn1955hungarian}
H.~W. Kuhn, ``The {Hungarian} method for the assignment problem,'' \emph{Naval Research Logistics Quarterly}, vol.~2, no. 1--2, pp. 83--97, 1955.

\bibitem{milletari2016vnet}
F.~Milletari, N.~Navab, and S.-A. Ahmadi, ``{V-Net}: Fully convolutional neural networks for volumetric medical image segmentation,'' in \emph{Proceedings of the International Conference on 3D Vision}, 2016, pp. 565--571.

\bibitem{khosla2020supervised}
P.~Khosla, P.~Teterwak, C.~Wang, A.~Sarna, Y.~Tian, P.~Isola, A.~Maschinot, C.~Liu, and D.~Krishnan, ``Supervised contrastive learning,'' in \emph{Advances in Neural Information Processing Systems}, vol.~33, 2020, pp. 18\,661--18\,673.

\bibitem{luiten2021hota}
J.~Luiten, A.~O{\v{s}}ep, P.~Dendorfer, P.~Torr, A.~Geiger, L.~Leal-Taix{\'e}, and B.~Leibe, ``{HOTA}: A higher order metric for evaluating multi-object tracking,'' \emph{International Journal of Computer Vision}, vol. 129, no.~2, pp. 548--578, 2021.

\bibitem{bernardin2008evaluating}
K.~Bernardin and R.~Stiefelhagen, ``Evaluating multiple object tracking performance: The {CLEAR MOT} metrics,'' \emph{EURASIP Journal on Image and Video Processing}, vol. 2008, pp. 1--10, 2008.

\bibitem{shi2019pointrcnn}
S.~Shi, X.~Wang, and H.~Li, ``{PointRCNN}: {3D} object proposal generation and detection from point cloud,'' in \emph{Proceedings of the IEEE/CVF Conference on Computer Vision and Pattern Recognition}, 2019, pp. 770--779.

\bibitem{loshchilov2019decoupled}
I.~Loshchilov and F.~Hutter, ``Decoupled weight decay regularization,'' in \emph{Proceedings of the International Conference on Learning Representations}, 2019.

\end{thebibliography}

\end{document}